%% file: main.tex
\documentclass[10pt,twocolumn,letterpaper]{article}
\usepackage[T1]{fontenc}
\usepackage{times}
\usepackage{microtype}
\usepackage[left=0.8125in,right=0.8125in,top=1in,bottom=1.125in,columnsep=0.3125in]{geometry}
\usepackage{amsmath,amssymb,booktabs}

\usepackage{graphicx}
\usepackage[font=small,labelfont=bf,labelsep=period]{caption}
\usepackage[numbers,sort&compress]{natbib}
\usepackage[hyphens]{url}
\usepackage{xcolor}
\definecolor{linkink}{HTML}{414A78}
\usepackage[colorlinks,allcolors=linkink]{hyperref}
\hypersetup{
  pdftitle={Sigma0: From Human Interaction and Motion to Humanoid Loco-Manipulation},
  pdfauthor={Zerong Guan, Xuhua Song, Duo Liu, Erxin Guo, Jiaxu Kang, Feifan Wen, Shuo Yang, Weili Guan}
}

\title{\texorpdfstring{$\Sigma_0$}{Sigma0}: From Human Interaction and Motion to Humanoid Loco-Manipulation}
\author{%
  Zerong Guan\textsuperscript{1}\qquad Xuhua Song\textsuperscript{1}\qquad
  Duo Liu\textsuperscript{1}\qquad Erxin Guo\textsuperscript{1}\\[1pt]
  Jiaxu Kang\textsuperscript{1}\qquad Feifan Wen\textsuperscript{1}\qquad
  Shuo Yang\textsuperscript{1,*}\qquad Weili Guan\textsuperscript{1,*}\\[4pt]
  {\normalsize \textsuperscript{1}\,Harbin Institute of Technology, Shenzhen}\\[1pt]
  {\small \textsuperscript{*}\,Corresponding authors}
}

\makeatletter
\renewcommand{\@maketitle}{%
  \vspace*{4pt}
  \centering
  {\Large\bfseries \@title\par}
  \vspace{11pt}
  {\large\begin{tabular}{@{}c@{}}\@author\end{tabular}\par}
  \vspace{12pt}
  \input{sec/fig1_overview}\par
  \vspace{4pt}
}
\renewcommand{\@seccntformat}[1]{\csname the#1\endcsname\enspace}
\renewcommand{\section}{\@startsection{section}{1}{0pt}
  {-10pt plus -2pt minus -2pt}{7pt}{\normalfont\large\bfseries}}
\renewcommand{\subsection}{\@startsection{subsection}{2}{0pt}
  {-8pt plus -2pt minus -2pt}{5pt}{\normalfont\fontsize{11}{13}\selectfont\bfseries}}
\renewcommand{\subsubsection}{\@startsection{subsubsection}{3}{0pt}
  {-6pt plus -1pt minus -1pt}{3pt}{\normalfont\normalsize\bfseries}}
\makeatother
\renewenvironment{abstract}{\section*{Abstract}\noindent\ignorespaces}{\par}

\begin{document}
\raggedbottom
\maketitle
\input{sec/0_abstract}
\input{sec/1_intro}
\input{sec/2_related_work}
\input{sec/3_method}

\input{sec/4_experiments}

\input{sec/5_conclusion}
\pdfbookmark[1]{LLM Usage Statement}{llm}
\input{sec/5_llm_usage}

\clearpage
\pdfbookmark[1]{References}{references}
\begingroup
\small

\input{sec/references}
\endgroup
\end{document}

%% file: sec/fig1_overview.tex
\noindent\begin{minipage}{\textwidth}
    \captionsetup{hypcap=false}
    \centering
    \includegraphics[width=\linewidth]{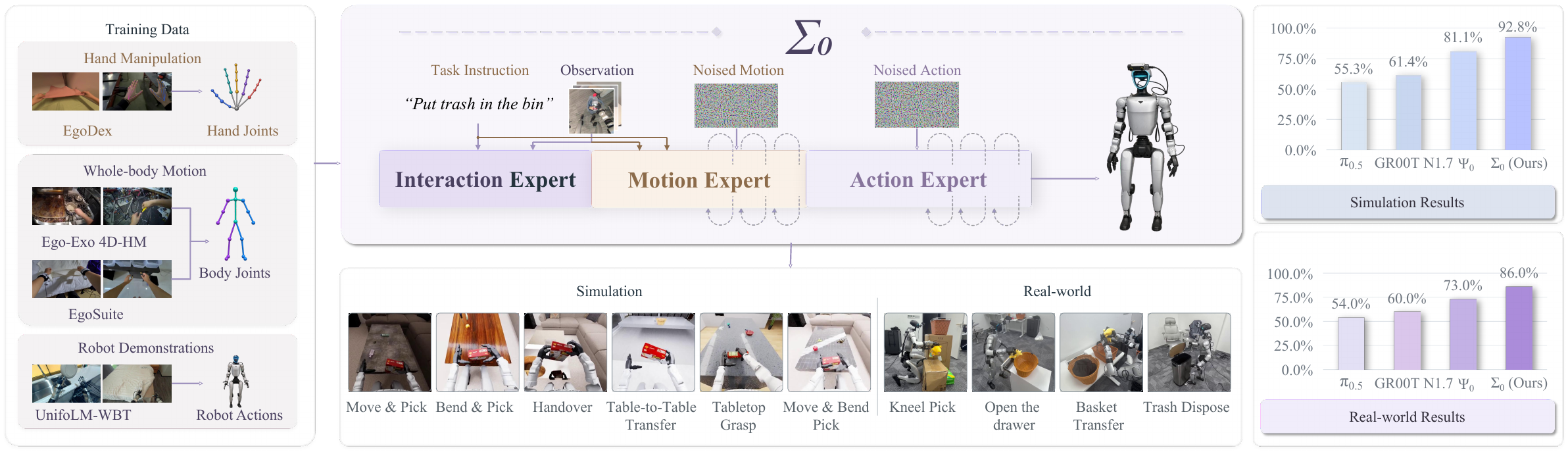}
    \captionof{figure}{\textbf{Overview of $\Sigma_0$.} Human hand-action and skeletal-motion supervision separately establish interaction and whole-body coordination priors. Robot post-training jointly adapts both priors with a unified Action Expert to generate robot-native body and hand actions, enabling humanoid loco-manipulation in simulation and the real world.}
    \label{fig:framework_overview}
\end{minipage}

%% file: sec/0_abstract.tex
\begin{abstract}
Humanoid loco-manipulation requires a robot to preserve a hand--object interaction while adapting its whole-body motion across varying initial states. Collecting synchronized whole-body teleoperation demonstrations is costly, yet egocentric videos offer scalable supervision at different action granularities: fine-grained wrist and fingertip trajectories capture object interaction, whereas sparse skeletal motion describes whole-body coordination. This supervision--execution asymmetry motivates learning the two priors separately and coupling them during robot control. We present $\Sigma_0$, a vision-language-action framework that learns an interaction prior through hand-action prediction and a coordination prior by jointly reconstructing observed skeletal motion and forecasting its future evolution. During robot-supervised post-training, the policy integrates both priors through proprioception-conditioned serial cross-attention, directly predicting robot-native body and hand actions without retargeting human pretraining trajectories. Across six SIMPLE tasks, $\Sigma_0$ achieves 92.8\% success, surpassing the strongest baseline by 8.1 percentage points. With matched UnifoLM robot post-training, $\Sigma_0$ achieves 83.3\% success using 10 task-specific demonstrations per task, versus 75.0\% for the variant without human-prior pretraining using 100. These results support data-efficient humanoid control from complementary human priors.
\end{abstract}

%% file: sec/1_intro.tex
\section{Introduction}
\label{sec:intro}

Humanoid loco-manipulation requires a robot to organize whole-body movement around an intended interaction. Consider opening a drawer: a humanoid facing the handle may reach and pull directly, whereas one standing beside it must turn, step, and adjust its torso before pulling. Both pursue the same intended hand--object interaction, but sustaining the pull requires a feasible stance whose realization depends on the robot's initial configuration. Whole-body teleoperation records particular realizations of an interaction; a few demonstrations may reveal the manipulation goal without covering the movements needed to achieve it from a different position or posture. Covering these variations requires additional teleoperated demonstrations~\cite{fu2025humanplus,he2025omnih2o}. The challenge is therefore interaction-conditioned whole-body adaptation: preserving the intended interaction while reorganizing locomotion and posture to make it possible.

This challenge demands two complementary forms of knowledge: object-directed interaction and whole-body coordination. Interaction specifies how the hands engage with an object; coordination captures the stepping, turning, and postural adjustments supporting that engagement. Hand trajectories alone do not determine a supporting stance, while skeletal motion alone does not determine the intended hand--object interaction. Crucially, these signals need not be jointly annotated in human demonstrations, even though they must be combined during execution. This creates a supervision--execution asymmetry: large-scale egocentric videos can separately teach a policy what interaction to preserve and how human body motion unfolds, while scarce robot demonstrations teach how to couple these priors given the robot's current proprioceptive state. By learning their coupling directly in the robot's native whole-body action space, a policy can realize the same interaction through different steps and postures rather than reproducing a fixed human motion.

Egocentric datasets provide scalable, complementary supervision~\cite{zheng2026egoscale,dynarobotics2026dyna2}. EgoDex pairs first-person video with 3D wrist and fingertip trajectories, enabling interaction-focused pretraining such as H-RDT~\cite{hoque2026egodex,bi2026hrdt}. Nymeria and Ego-Exo4D pair video with 3D body annotations, supporting PEVA's pose-conditioned video prediction and UniEgoMotion's visually conditioned motion modeling~\cite{ma2024nymeria,grauman2024egoexo4d,bai2025peva,patel2025uniegomotion}. Their shared visual modality makes it possible to relate image history to otherwise unseen body motion without obtaining hand and skeleton labels for the same recording. Existing humanoid VLAs address related but distinct forms of integration: WholeBodyVLA learns unified video-action latents with a separate locomotion controller~\cite{jiang2026wholebodyvla}; MotionWAM predicts whole-body actions from video-model features~\cite{zheng2026motionwam}; and RISE coordinates behavior-specialized experts trained from segmented robot demonstrations~\cite{kee2026rise}. In contrast, our focus is state-conditioned coupling of independently learned interaction and coordination priors. Rather than requiring jointly annotated human hand--skeleton motion or retargeting human pretraining trajectories, we learn these priors from separate egocentric data sources and use limited robot demonstrations to integrate them into executable whole-body actions.

We realize this idea with three experts in a vision-language-action (VLA) policy. The Interaction Expert, initialized from a vision-language model, learns object-directed hand behavior from egocentric videos labeled with 3D wrist and fingertip motion. The Motion Expert learns whole-body coordination representations from frame histories and task instructions, using sparse 3D skeleton supervision through joint past--future motion modeling. This joint objective makes temporal visual cues informative about body movements that are not directly visible; at inference, the expert provides predictive features rather than human skeletal trajectories to imitate or retarget. A robot-supervised Action Expert uses shared action tokens to alternately attend to both representations, conditioned on current proprioception, and directly predicts robot-native whole-body actions. Thus, rather than switching between locomotion and manipulation policies, the controller learns how the two priors should jointly shape each action from the robot's current configuration. A small set of target-robot demonstrations supplies this missing embodiment-specific coupling.

We evaluate $\Sigma_0$ on six SIMPLE tasks across three domain-randomization levels and four real-world loco-manipulation tasks. On SIMPLE, $\Sigma_0$ achieves 92.8\% overall success, surpassing the strongest baseline by 8.1 percentage points, with the largest gains on tasks requiring locomotion and postural adjustment during object interaction. On the four real-world tasks, $\Sigma_0$ achieves the highest average success rate of 86.0\%, exceeding the strongest baseline by 13.0 percentage points under matched demonstration budgets. On SIMPLE, $\Sigma_0$ outperforms Body-Token VLA by 6.7 percentage points using the same motion-data sources, visual history, and robot-adaptation budget.

%% file: sec/2_related_work.tex
\section{Related Work}
\label{sec:related_work}

\subsection{Humanoid Robot Policies}
\label{sec:related_humanoid_policies}

Whole-body tracking and teleoperation, including H2O, HumanPlus, OmniH2O, and SONIC, provide humanoids with control capabilities and demonstrations~\cite{he2024h2o,fu2025humanplus,he2025omnih2o,luo2025sonic}, while vision-language-action (VLA) policies map observations and instructions to actions~\cite{ding2025humanoidvla,nvidia2025groot}. Human-data pretraining transfers interaction knowledge: EgoDex provides detailed hand annotations~\cite{hoque2026egodex}, and H-RDT, $\Psi_0$, and related methods learn manipulation representations from human actions~\cite{bi2026hrdt,li2026scalablevla,wei2026psi0,yang2025egovla}. These objectives capture local interaction geometry without explicitly supervising the locomotion and postural adjustments supporting it.

Related policies exploit body annotations and predictive dynamics~\cite{bai2026hex,jiang2026wholebodyvla,shi2026egohumanoid,wang2026repwam,zheng2026motionwam}. Being-M0.7~\cite{yue2026beingm07} jointly predicts visual states and coarse body motion, without a dedicated human-pretraining objective for fine-grained object manipulation. Concurrent WholeBodyWAM studies explore controller-grounded coordination~\cite{li2026wholebodywam} or forecast future motion from historical 3D motion and language~\cite{zhang2026wholebodywam}. Concurrent $\lambda_0$~\cite{lambda0} maps synchronized whole-body human demonstrations into G1-aligned observations, states, and SONIC-latent body-action targets through robot-specific alignment and controller rollouts. This embeds morphology- and controller-specific inductive biases in human supervision.

$\Sigma_0$ addresses interaction-conditioned whole-body adaptation through modeling choices tailored to interaction geometry and temporal coordination. Autoregressive hand-action token prediction fine-tunes a large pretrained vision--language model (VLM) to ground visual--language representations in object-directed manipulation. A motion diffusion Transformer (DiT) jointly reconstructs and forecasts skeletal trajectories conditioned on egocentric observations and task instructions, modeling continuous body motion through bidirectional temporal attention. This captures coordination across body parts over observed and future intervals, including motion outside the camera's view. Both objectives use human annotations in their respective motion spaces, accommodating independently annotated datasets while deferring target-specific action supervision to robot training. Robot demonstrations then jointly adapt these representations through proprioception-conditioned action learning, allowing locomotion and posture to vary with the robot's current configuration while preserving the intended interaction.

\subsection{Egocentric Human Motion Generation}
\label{sec:related_egocentric_motion}

Large-scale motion corpora such as AMASS provide a foundation for learning human motion priors~\cite{mahmood2019amass}, while HumanML3D and Motion-X further associate body trajectories with language descriptions~\cite{guo2022humanml3d,lin2023motionx}. Diffusion models and motion language models use this supervision to generate temporally coherent human motion that satisfies semantic conditions~\cite{tevet2023mdm,jiang2023motiongpt}. Generated human motion has also been used as a reference for interactive humanoid control, demonstrating its applicability to robotics~\cite{ge2026egoprimo}. Egocentric video datasets and datasets with synchronized motion capture further connect human behavior to its surrounding scene, providing a basis for visually conditioned motion modeling~\cite{grauman2022ego4d,grauman2024egoexo4d,ma2024nymeria}.

Egocentric motion reconstruction combines visual cues, head motion, and human body priors to recover the camera wearer's full-body motion~\cite{li2023egoego,yi2025egoallo,guzov2025hmd2}. Subsequent work extends scene-conditioned motion modeling to future prediction and unifies motion reconstruction, forecasting, and generation~\cite{patel2025uniegomotion}. Joint visual and motion prediction further models the temporal relationship between egocentric observations and body motion, learning how they evolve together~\cite{chen2025egoagent,xiu2026egotwin}. Inspired by these efforts, we predict sparse 3D skeletal trajectories conditioned on a short history of egocentric visual observations and a task instruction to learn a whole-body coordination prior. Through trajectory supervision, we focus on the temporal coordination of different body parts as the body progressively prepares for object interaction.

%% file: sec/3_method.tex
\input{sec/fig2_architecture}

\section{Method}
\label{sec:method}

\input{sec/3_1_problem_formulation}

\subsection{Complementary Human Prior Learning}
\label{sec:human_priors}
\input{sec/3_2_interaction_prior}
\input{sec/3_2_motion_prior}

\input{sec/4_task_figure}

\input{sec/3_3_action_learning}

%% file: sec/fig2_architecture.tex
\begin{figure*}[!t]
    \centering
    \includegraphics[width=\textwidth]{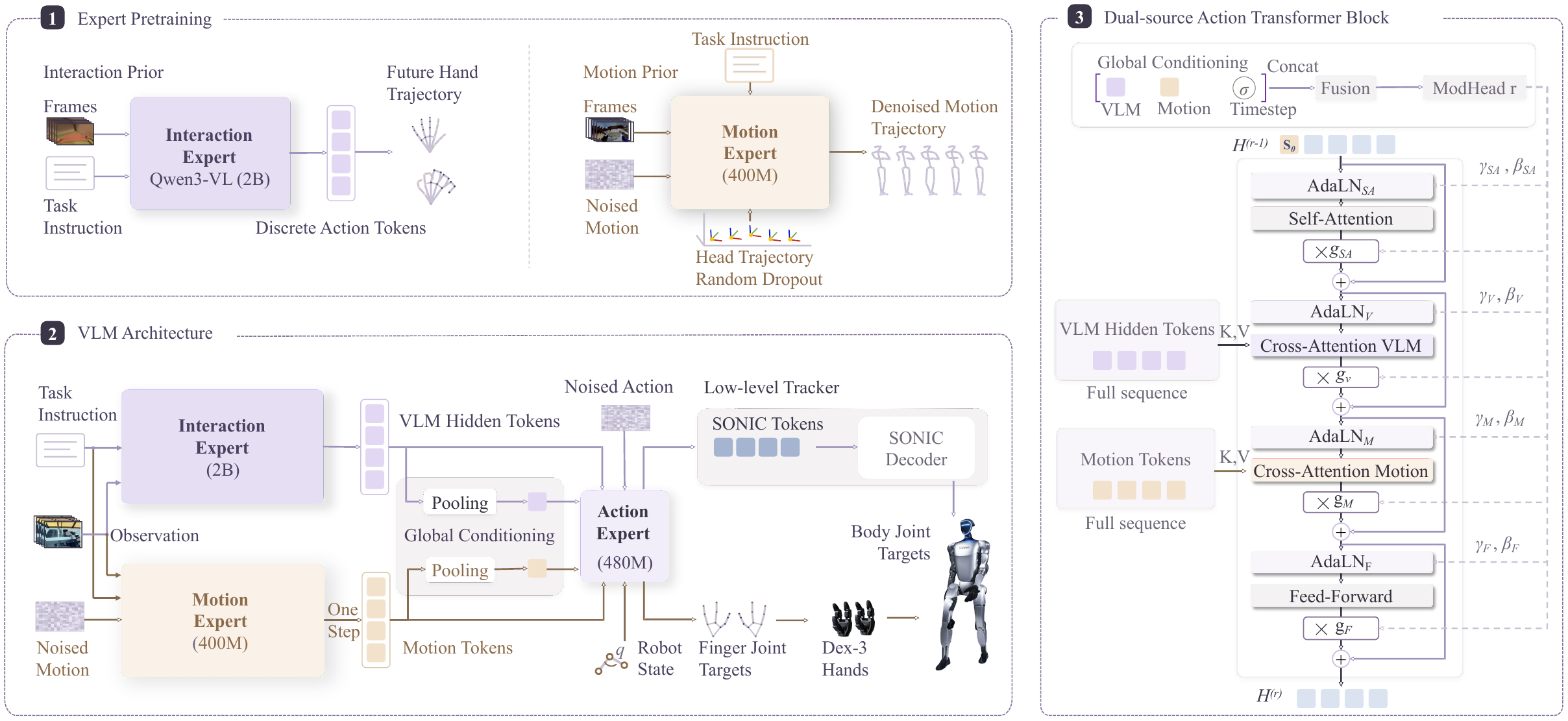}
    \caption{\textbf{Training and architecture of $\Sigma_0$.} \textbf{(1)}~The Interaction and Motion Experts are separately pretrained through hand-action token prediction and whole-body motion reconstruction and forecasting. Both experts receive visual observations and task instructions. \textbf{(2)}~Both experts are jointly adapted with an Action Expert that combines interaction tokens, one-step motion features, and robot state to predict SONIC body latents and hand-joint actions. \textbf{(3)}~Each block serially attends to both prior sequences; pooled summaries and the action-flow time control AdaLN and residual gates.}
    \label{fig:training_architecture}
\end{figure*}

%% file: sec/3_1_problem_formulation.tex
\subsection{Problem Formulation}
\label{sec:problem_formulation}

We study language-conditioned humanoid whole-body manipulation with limited robot demonstrations. Given egocentric visual observations $\mathcal{V}_t$, robot proprioception $s_t$, and a task instruction $\ell$, the goal is to predict a robot action chunk $A^R_{t:t+H-1}$ over the next $H$ steps. The visual input $\mathcal{V}_t$ consists of the current RGB frame and five preceding frames sampled at $0.2$\,s intervals, covering one second of visual history.

The same object interaction goal may require different whole-body movements from different body configurations. Alongside the interaction representation $Z_V=F_\phi(\mathcal{V}_t,\ell)$, we introduce a motion representation $Z_M$ learned through whole-body motion prediction to provide temporal coordination information that supports interaction. We model the conditional joint distribution of actions and motion representations as
\begin{equation}
    \begin{aligned}
        &p_{\phi,\theta,\psi}(A^R_{t:t+H-1},Z_M\mid\mathcal{V}_t,s_t,\ell) \\
        &=\underbrace{p_\psi(A^R_{t:t+H-1}\mid Z_V,Z_M,s_t)}_{\text{Action Expert}}
        \underbrace{q_\theta(Z_M\mid\mathcal{V}_t,\ell)}_{\text{Motion Expert}}.
    \end{aligned}
    \label{eq:policy_factorization}
\end{equation}
Here, $q_\theta$ is the motion representation distribution induced by the motion prediction network. Both prior representations are conditioned on the visual history and task instruction. The Action Expert combines both representations with robot proprioception to learn whole-body actions suited to the current body configuration.

As shown in Figure~\ref{fig:training_architecture}, we separately pretrain the two experts using human hand-interaction data $\mathcal{D}_I$ and whole-body motion data $\mathcal{D}_M$, then jointly post-train the model on robot demonstrations $\mathcal{D}_R$.

%% file: sec/3_2_interaction_prior.tex
\subsubsection{Interaction-Oriented Pretraining}
\label{sec:interaction_prior}

Inspired by the human interaction pretraining strategy of $\Psi_0$~\cite{wei2026psi0}, we use Qwen3-VL-2B~\cite{bai2025qwen3vl} as the Interaction Expert and learn task-relevant visual-action representations from egocentric hand-manipulation data in EgoDex~\cite{hoque2026egodex}. We represent the wrist poses and fingertip motion of both hands as a 48-dimensional hand-action sequence $A^H$, then encode it into discrete action tokens $y=\operatorname{FAST}(A^H)$ using the FAST tokenizer~\cite{pertsch2025fast}. In a minibatch $\mathcal{B}$ from $\mathcal{D}_I$, example $i$ has six observed frames $\mathcal{V}_i$, instruction $\ell_i$, and $N_i$ valid target tokens. We minimize the mean negative log-likelihood per target token,
\begin{equation}
    \mathcal{L}_I =
    -\frac{\sum_{i\in\mathcal{B}}\sum_{j=1}^{N_i}
      \log p_\phi(y_{i,j}\mid\mathcal{V}_i,\ell_i,y_{i,<j})}
      {\sum_{i\in\mathcal{B}} N_i}.
    \label{eq:interaction_loss}
\end{equation}
After pretraining, we extract the complete multimodal hidden sequence $Z_V\in\mathbb{R}^{N_V\times2048}$ from the final layer of the vision-language backbone as the interaction representation for subsequent robot action learning.

%% file: sec/3_2_motion_prior.tex
\subsubsection{Predictive Whole-Body Motion Pretraining}
\label{sec:motion_prior}

We pretrain a motion Transformer on EgoSuite~\cite{lightwheel2026egosuite} and Ego-Exo4D-HM~\cite{maddukuri2026egoexo4dhumanmeshesdataset} for whole-body coordination. Each state $m_k\in\mathbb{R}^{119}$ contains 12 body-joint poses, reference increments, and foot contacts in camera-ground coordinates~\cite{patel2025uniegomotion} (Figure~\ref{fig:motion_representation}). Conditioned on frozen DINOv2 features~\cite{oquab2023dinov2} from $\mathcal{V}_t$ and task instruction $\ell$, it jointly denoises an 11-state motion window covering six observed and five future states. Camera-trajectory conditioning is randomly dropped during pretraining, enabling feature extraction from visual observations and task instructions for robot control.

\input{sec/fig3_motion_representation}

\paragraph{Motion prediction objective.}
We directly predict a velocity field using conditional flow matching~\cite{lipman2022flow}. Let $X_0\in\mathbb{R}^{11\times119}$ denote a normalized motion sequence. On valid channels, noisy motion and the target velocity are
\begingroup\predisplaypenalty=0\relax
\begin{equation}
    \begin{aligned}
        X_\tau &= (1-\tau)X_0+\tau\epsilon, \\
        u_M^\star &= \epsilon-X_0,
    \end{aligned}
    \label{eq:motion_path}
\end{equation}
\endgroup
where $\epsilon\sim\mathcal{N}(0,I)$ and $\mathcal{C}$ denotes visual and task-instruction conditions, together with available camera-trajectory inputs. The endpoints $\tau=0$ and $\tau=1$ correspond to clean motion and pure noise, respectively. We train the velocity network $v_\theta$ using
\begin{equation}
    \mathcal{L}_M=\mathbb{E}\!\left[
        \left\|v_\theta(X_\tau,\tau;\mathcal{C})-u_M^\star\right\|_{\mathbf{B},\mathbf{w}}^2
    \right].
    \label{eq:motion_loss}
\end{equation}
Here, $\|\cdot\|_{\mathbf{B},\mathbf{w}}^2$ denotes the weighted squared error over valid motion labels. Joint denoising models observed motion and its future continuation as a unified temporal sequence, yielding predictive coordination representations through bidirectional attention.

\paragraph{One-step motion feature extraction.}
We extract coordination features after one Euler denoising step~\cite{ma2026dit4dit}. Starting from $X_1\sim\mathcal{N}(0,I)$ with visual and task-instruction conditions $\mathcal{C}_{\mathrm{vl}}$, we compute
\begin{equation}
    \begin{aligned}
        X_{0.9} &= X_1-0.1\,v_\theta(X_1,1;\mathcal{C}_{\mathrm{vl}}), \\
        Z_M &= h_\theta(X_{0.9},0.9;\mathcal{C}_{\mathrm{vl}}).
    \end{aligned}
    \label{eq:motion_prior_tokens}
\end{equation}
Here, $h_\theta$ returns the final hidden motion tokens before the velocity output projection, giving $Z_M\in\mathbb{R}^{11\times768}$. These tokens provide a coordination representation for robot action prediction without full motion denoising.

%% file: sec/fig3_motion_representation.tex
\begin{figure}[!t]
    \centering
    \includegraphics[width=\columnwidth]{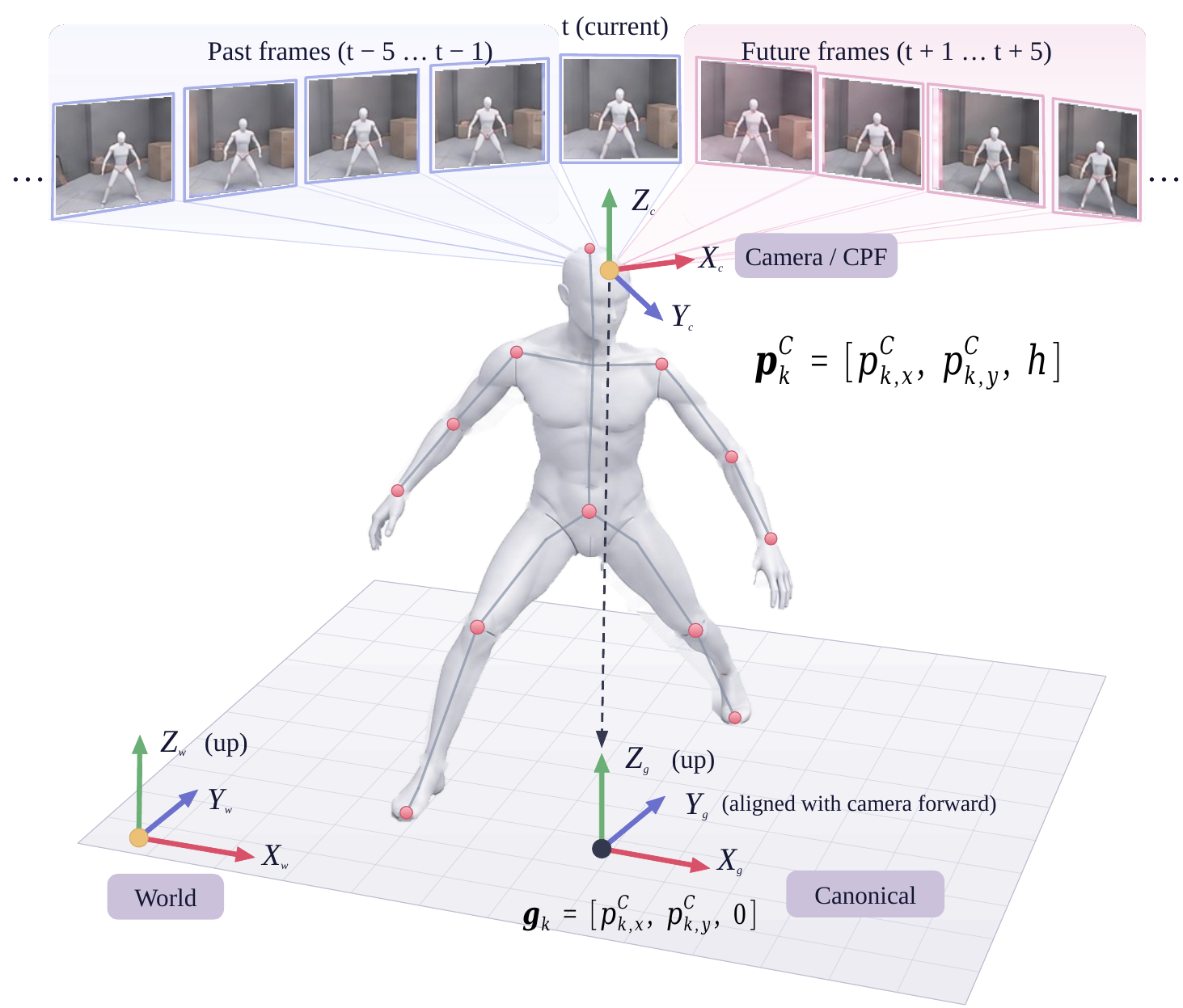}
    \caption{\textbf{Whole-body motion representation.} Six images condition 11-frame reconstruction and prediction of 12 body joints in camera-ground coordinates ($h$: camera height; ground at $z=0$).}
    \label{fig:motion_representation}
\end{figure}

%% file: sec/4_task_figure.tex
\newsavebox{\realworldtasknaturalbox}
\newlength{\realworldpanelheight}
\newlength{\realworldouterheight}
\begin{figure*}[!t]
    \centering
    \sbox{\realworldtasknaturalbox}{\includegraphics[width=0.59\textwidth]{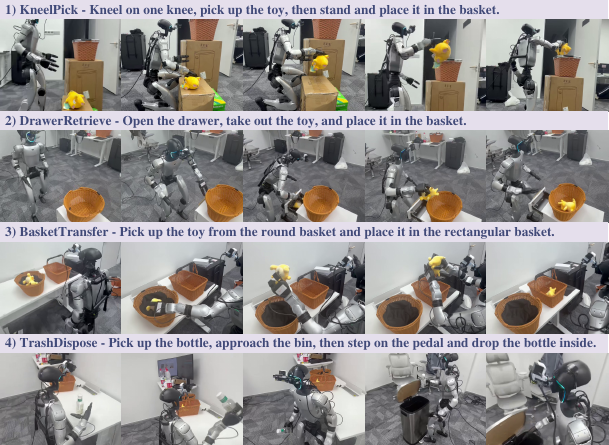}}
    \setlength{\realworldpanelheight}{0.40\textwidth}
    \setlength{\realworldouterheight}{\ht\realworldtasknaturalbox}
    \noindent\begin{minipage}[t]{0.40\textwidth}
        \vspace{0pt}
        \centering
        {\small\bfseries (a) Hardware \& Teleoperation Setup\par}
        \vspace{3pt}
        \offinterlineskip
        \vbox to \realworldouterheight{\vfil\hbox to \linewidth{%
            \hfil\includegraphics[width=\linewidth]{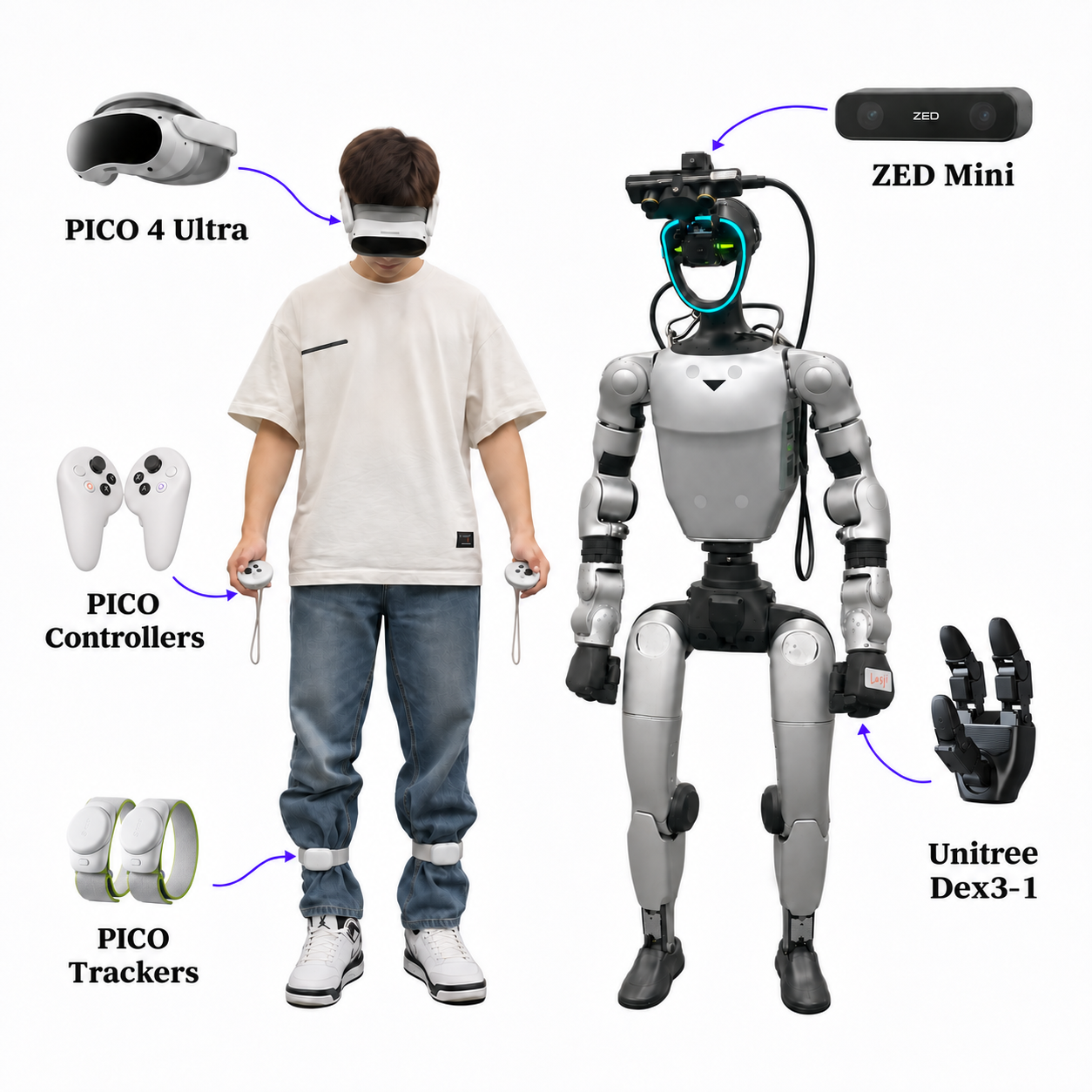}\hfil}\vfil}
    \end{minipage}\hfill%
    \begin{minipage}[t]{0.59\textwidth}
        \vspace{0pt}
        \centering
        {\small\bfseries (b) Real-World Loco-Manipulation Tasks\par}
        \vspace{3pt}
        \offinterlineskip
        \vbox to \realworldouterheight{\vfil\hbox to \linewidth{%
            \hfil\includegraphics[height=\realworldpanelheight]{figures/real_world_task_sequences.pdf}\hfil}\vfil}
    \end{minipage}
    \caption{\textbf{Real-world platform and task demonstrations.} (a) Hardware and VR teleoperation setup. (b) Five keyframes per task, ordered from left to right, show kneeling pickup, drawer retrieval, basket transfer, and bottle disposal.}
    \label{fig:real_world_tasks}
\end{figure*}

%% file: sec/3_3_action_learning.tex
\subsection{Dual-Prior-Guided Humanoid Action Learning}
\label{sec:action_learning}

To jointly use interaction and motion priors for robot action generation, we build a Dual-Prior-Guided Action Expert that selectively reads both representations through cross-attention and uses global summaries to modulate action-feature updates.

Given $Z_V$ and $Z_M$, we project the complete representations into the Action Expert's hidden space as separate cross-attention contexts $C_V$ and $C_M$. We also obtain global summaries $p_V$ and $p_M$ through mean pooling and fuse them with the action-flow time embedding to form a modulation signal:
\begin{equation}
    \begin{aligned}
        p_V &= \operatorname{MeanPool}(Z_V), \\
        p_M &= \operatorname{MeanPool}(Z_M), \\
        c_\sigma &= f_{\mathrm{fuse}}\!\left(
            [P_V^g(p_V);P_M^g(p_M);e(\sigma)]
        \right).
    \end{aligned}
    \label{eq:prior_modulation}
\end{equation}
Mean pooling considers only valid tokens. The projections $P_V^g$ and $P_M^g$ are independent, and $e(\sigma)$ embeds the action-flow time.

The Action Expert uses a six-layer Transformer. We encode robot proprioception $s_t$ as a state token and concatenate it with the noisy action tokens to form the initial hidden sequence $H^{(0)}=[E_s(s_t);E_A(A_\sigma)+P_A]$. Each layer first uses self-attention to connect state and action tokens, then sequentially accesses both priors. Let $H_S^{(r)}$ denote the features after self-attention in layer $r$. The two cross-attention updates are
\begin{equation}
    \begin{aligned}
        H_V^{(r)} &= H_S^{(r)}+g_V^{(r)}\odot
        \operatorname{CA}_V^{(r)}(\widehat{H}_S^{(r)},C_V), \\
        H_M^{(r)} &= H_V^{(r)}+g_M^{(r)}\odot
        \operatorname{CA}_M^{(r)}(\widehat{H}_V^{(r)},C_M).
    \end{aligned}
    \label{eq:dual_prior_attention}
\end{equation}
Here, $\widehat{H}_S^{(r)}$ and $\widehat{H}_V^{(r)}$ are adaptively normalized features, and $g_V^{(r)}$ and $g_M^{(r)}$ are the corresponding residual gates. Both cross-attention modules use the state and action hidden sequence as queries, with $C_V$ and $C_M$ supplying keys and values to retrieve information relevant to action generation.

Each attention and feed-forward submodule has its own adaptive layer normalization (AdaLN) and gated residual connection. For a submodule $b$, conditional modulation is defined as
\begin{equation}
    \begin{aligned}
        \operatorname{AdaLN}_b(H;c_\sigma)
        &=(1+\gamma_b)\odot\operatorname{LN}(H)+\beta_b, \\
        [\gamma_b,\beta_b,g_b]&=f_b(c_\sigma).
    \end{aligned}
    \label{eq:action_adaln}
\end{equation}
The parameters $\gamma_b$, $\beta_b$, and $g_b$ control feature scaling, shifting, and residual updates, respectively. Proprioception participates in feature updates through self-attention, conditioning action generation on the robot's current body configuration.

\input{sec/4_simulation_table}

We post-train on UnifoLM-WBT teleoperation data~\cite{unitree2026unifolmwbt} to jointly adapt the human priors and learn their state-conditioned coupling for coordinated body and hand control. Following SONIC~v1.1~\cite{luo2025sonic}, each action comprises a 64-dimensional body-motion latent and 14 hand-joint targets:
\begin{equation}
    \begin{aligned}
        a_t^R&=(z_t^{\mathrm{SONIC}},q_t^{\mathrm{hand}}), \\
        z_t^{\mathrm{SONIC}}&\in\mathbb{R}^{64},\qquad
        q_t^{\mathrm{hand}}\in\mathbb{R}^{14}.
    \end{aligned}
    \label{eq:robot_action_interface}
\end{equation}
The Action Expert jointly predicts both components in continuous space. We formulate robot action-chunk prediction using conditional flow matching~\cite{lipman2022flow}. Let $A_0$ denote a ground-truth action chunk of length $H$, $\epsilon\sim\mathcal{N}(0,I)$ Gaussian noise, and $\sigma\sim\mathcal{U}(0,1)$ the flow time. The noisy action $A_\sigma$ and target velocity $u^\star$ are defined as
\begin{equation}
    A_\sigma=(1-\sigma)A_0+\sigma\epsilon,\qquad u^\star=\epsilon-A_0.
    \label{eq:action_flow_path}
\end{equation}
The Action Expert $v_\psi$ predicts the velocity from the noisy action, flow time, interaction and motion representations, and robot proprioception:
\begin{equation}
    \mathcal{L}_A=\mathbb{E}\!\left[
        \left\|v_\psi(A_\sigma,\sigma;Z_V,Z_M,s_t)-u^\star\right\|_{\mathbf{B}_A,\mathbf{w}_A}^2
    \right].
    \label{eq:action_flow_loss}
\end{equation}
Here, $\mathbf{B}_A$ and $\mathbf{w}_A$ denote the action-validity mask and channel weights. The 78-dimensional actions are padded to 80 dimensions, with padding excluded from the loss. We jointly optimize all three experts while keeping DINOv2 frozen, then fine-tune the policy on task-specific demonstrations using the same action objective.

At inference, we extract both prior representations once per action chunk and reuse them throughout action denoising. Starting from Gaussian noise, the Action Expert generates a robot action chunk by Euler integration from $\sigma=1$ to $\sigma=0$. The predicted SONIC latent is passed through finite scalar quantization (FSQ)~\cite{mentzer2023fsq} and converted into body-joint control commands by the SONIC low-level controller; hand actions are executed through a separate joint-control interface. For brevity, write $\widehat a_t^R=(\widehat z_t,\widehat q_t)$ for the predicted SONIC latent and hand actions:
\begin{equation}
    \widehat a_t^R
    \xrightarrow{\mathrm{FSQ}}(Q_{\mathrm{FSQ}}(\widehat z_t),\widehat q_t)
    \xrightarrow{\mathrm{Control}}(a_t^{\mathrm{body}},a_t^{\mathrm{hand}}).
    \label{eq:action_execution}
\end{equation}

%% file: sec/4_simulation_table.tex
\begin{table*}[t]
    \centering
    \caption{\textbf{SIMPLE task performance.} Success rates (\%) are reported in Level 0/1/2 order for each task. Average is computed across the six tasks at each level; Overall averages all 18 task--level pairs.}
    \label{tab:simulation_results}
    \footnotesize
    \setlength{\tabcolsep}{3pt}
    \renewcommand{\arraystretch}{1.10}
    \begin{tabular*}{\textwidth}{@{\extracolsep{\fill}}l*{8}{c}@{}}
        \toprule
        Model & XMovePick & BendPick & Handover & Mobile P\&P & Grasp & XMoveBendPick & Average & Overall \\
        \midrule
        $\pi_{0.5}$~\cite{black2025pi05}
        & 75/60/40 & 90/80/65 & 65/55/50 & 40/30/20 & 95/90/75 & 35/20/10 & 66.7/55.8/43.3 & 55.3 \\
        DreamZero~\cite{ye2026dreamzero}
        & 70/65/70 & 75/60/60 & 85/80/65 & 45/50/40 & 80/90/70 & 65/50/45 & 70.0/65.8/58.3 & 64.7 \\
        Cosmos~3~\cite{nvidia2026cosmos3}
        & 80/85/85 & 95/90/65 & 85/90/90 & 85/80/75 & 100/90/85 & 80/80/70 & 87.5/85.8/78.3 & 83.9 \\
        OpenWAM-$\alpha$~\cite{wang2026openwam}
        & 95/90/80 & 95/85/80 & 100/95/85 & 80/70/60 & 100/95/90 & 85/80/60 & 92.5/85.8/75.8 & 84.7 \\
        GR00T~N1.7~\cite{nvidia2026grootn17}
        & 75/65/50 & 85/75/60 & 80/70/60 & 45/35/20 & 95/85/75 & 55/45/30 & 72.5/62.5/49.2 & 61.4 \\
        $\Psi_0$~\cite{wei2026psi0}
        & 100/80/65 & 90/85/95 & 65/80/95 & 75/70/60 & 100/95/85 & 80/75/65 & 85.0/80.8/77.5 & 81.1 \\
        \midrule
        \textbf{$\Sigma_0$ (Ours)}
        & 100/95/90 & 100/90/85 & 90/90/100 & 100/95/75 & 100/100/95 & 95/90/80 & \textbf{97.5/93.3/87.5} & \textbf{92.8} \\
        \bottomrule
    \end{tabular*}
\end{table*}

%% file: sec/4_experiments.tex
\section{Experiments}
\label{sec:experiments}

\subsection{Experimental Setup}
\label{sec:experimental_setup}

\subsubsection{Hardware Setup}
\label{sec:hardware_setup}
We use a Unitree G1 with 29 whole-body degrees of freedom (DoF) and two three-finger Dex3-1 hands, each with 7 actuated DoF. A head-mounted ZED Mini camera provides egocentric RGB observations. A pretrained whole-body controller executes 64-dimensional SONIC motion latents at 50~Hz; 14-dimensional hand-joint actions use a separate control interface.

\subsubsection{VR-Based Whole-Body Teleoperation}
\label{sec:vr_teleoperation}
Our PICO-based VR system captures operator motion using a headset, two ankle-mounted trackers, and two handheld controllers. Our pipeline uses XRoboToolkit for real-time operator tracking~\cite{zhao2025xrobotoolkit} and SONIC for G1 whole-body retargeting~\cite{luo2025sonic}. We record synchronized egocentric RGB observations, robot proprioception, SONIC latents, and hand-joint actions for task-specific fine-tuning.

\subsubsection{Baselines}
\label{sec:baselines}
In simulation, we compare with $\pi_{0.5}$~\cite{black2025pi05}, DreamZero~\cite{ye2026dreamzero}, \mbox{Cosmos 3}~\cite{nvidia2026cosmos3}, \mbox{OpenWAM-$\alpha$}~\cite{wang2026openwam}, GR00T~N1.7~\cite{nvidia2026grootn17}, and $\Psi_0$~\cite{wei2026psi0}. Real-world comparisons use $\pi_{0.5}$, GR00T~N1.7, and $\Psi_0$. All methods share task-specific fine-tuning data, the G1--SONIC control interface, evaluation initializations, and success criteria.

\subsection{Simulation Experiments}
\label{sec:simulation_experiments}

We evaluate $\Sigma_0$ on the six SIMPLE tasks~\cite{wei2026simple} under three domain-randomization levels (L0--L2). For each task, we collect 100 demonstrations for task-specific fine-tuning. SONIC~v1.1~\cite{luo2025sonic} is used for both data collection and policy execution. Each method is evaluated in 20 trials per task at each level, for a total of 360 trials. Table~\ref{tab:simulation_results} reports the simulation results.

$\Sigma_0$ achieves 92.8\% overall success, exceeding the strongest baseline, OpenWAM-$\alpha$ (84.7\%), by 8.1 percentage points. On Mobile P\&P and XMoveBendPick, which require locomotion and body adjustment during object interaction, success reaches 90.0\% and 88.3\%, respectively, with the largest margins over the best baselines (10.0 and 11.7 percentage points). This advantage extends across L0--L2, including 87.5\% success at L2 versus 78.3\% for the best baseline, Cosmos~3. Averaged across levels, $\Sigma_0$ leads on five tasks and ties OpenWAM-$\alpha$ on Handover at 93.3\%. This pattern supports complementing transferable interaction representations with dedicated whole-body coordination priors.

\subsection{Real-World Loco-Manipulation}
\label{sec:real_world_loco_manipulation}

We evaluate $\Sigma_0$ on four real-world tasks: \mbox{KneelPick}, \mbox{DrawerRetrieve}, \mbox{BasketTransfer}, and \mbox{TrashDispose} (Fig.~\ref{fig:real_world_tasks}(b)). These tasks span kneeling pickup, drawer retrieval, basket-to-basket transfer, and bottle disposal, requiring coordinated body positioning and hand--object interaction. We collect 100 teleoperated demonstrations per task and use the same data to fine-tune all methods. Each method is evaluated in 25 trials per task, totaling 100 trials.

\input{sec/4_results_figure}

Figure~\ref{fig:real_world_success} reports full-task success rates. $\Sigma_0$ achieves 86.0\% average success, exceeding the strongest baseline, $\Psi_0$ (73.0\%), by 13.0 percentage points and leading on all four tasks.

\subsection{Whole-Body Adaptation to Spatial Variations}
\label{sec:execution_generalization}

\input{sec/4_generalization_settings_figure}
\input{sec/4_generalization_figure}

Keeping interaction goals fixed, we vary either initial relative pose (distance and heading to the grasp target) or interaction height on XMoveBendPick and Mobile P\&P in SIMPLE~\cite{wei2026simple} (Fig.~\ref{fig:execution_generalization_settings}). Height varies at the grasp and destination tables, respectively. All variants retain the same architecture and visual inputs, differing only in human-prior pretraining. Without motion pretraining, the full Motion Expert is randomly initialized and jointly optimized during robot post-training. All use 100 self-collected demonstrations per task and identical robot training budgets. Each model undergoes 40 trials per task and condition without test-time adaptation (160 total).

As shown in Figure~\ref{fig:execution_generalization}, $\Sigma_0$ achieves a mean success rate of 75.6\% across the four conditions, compared with 60.0\% without interaction pretraining, 55.6\% without motion pretraining, and 48.1\% without both. The full model leads in every condition, with gains spanning both tasks and spatial variations. On XMoveBendPick, Full completes 31 of 40 trials from a shifted pose, compared with 24 without motion pretraining. At the raised table, Full completes 32 of 40, compared with 26 without interaction pretraining. The policy must bring the box within reach and adjust hand contact to lift it. Across both shifts, removing either prior reduces full-task success.

\input{sec/4_4_ablation_studies}

%% file: sec/4_results_figure.tex
\begin{figure}[t]
    \centering
    \includegraphics[width=\columnwidth]{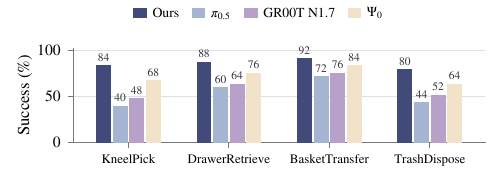}
    \caption{\textbf{Real-world full-task success.} Each method is evaluated in 25 trials per task.}
    \label{fig:real_world_success}
\end{figure}

%% file: sec/4_generalization_settings_figure.tex
\begin{figure}[t]
    \centering
    \includegraphics[width=\columnwidth,trim=0bp 18.5bp 0bp 0bp,clip]{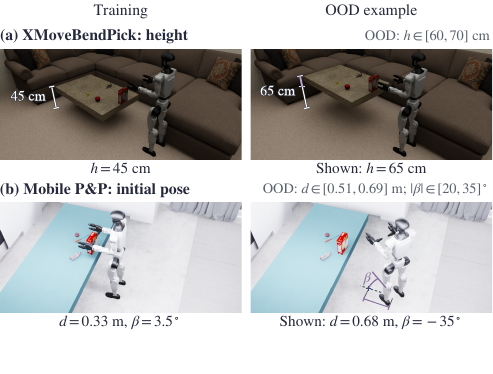}
    \caption{\textbf{Training and OOD configurations.} Headers give rounded OOD ranges; image labels give example values. Both shifts are evaluated on both tasks.}
    \label{fig:execution_generalization_settings}
\end{figure}

%% file: sec/4_generalization_figure.tex
\begin{figure}[!t]
    \centering
    \includegraphics[width=\columnwidth]{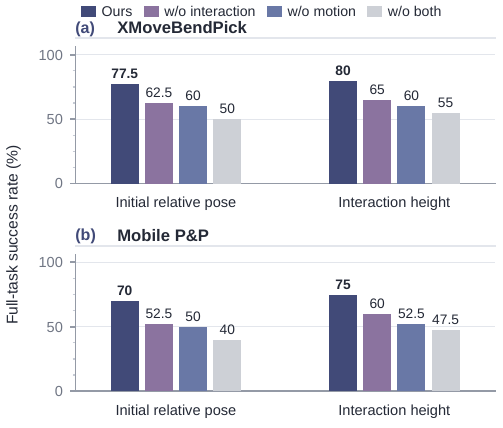}
    \caption{\textbf{Generalization to unseen configurations.} Full-task success (\%) over 40 trials per condition. All variants use the same architecture and visual inputs.}
    \label{fig:execution_generalization}
\end{figure}

%% file: sec/4_4_ablation_studies.tex
\subsection{Ablations and Analysis}
\label{sec:ablation_studies}

\noindent\textbf{a) Human Pretraining and Task-Specific Data Efficiency.}
Full and w/o both undergo the same UnifoLM-WBT robot post-training, followed by task adaptation with 10, 25, 50, and 100 demonstrations per task under matched subsets and update budgets. With 100 demonstrations, human pretraining increases success from 75.0\% to 92.8\%. With ten demonstrations, Full achieves 83.3\%, exceeding w/o both by 8.3 points and DreamZero (64.7\%), both using 100 (Fig.~\ref{fig:ablation_analysis}(a)). Human interaction and coordination priors thus complement knowledge acquired through robot post-training, enabling stronger task performance with one tenth of the task-specific demonstrations.\par

\input{sec/4_ablation_table}
\input{sec/4_ablation_analysis_figure}

\noindent\textbf{b) Predictive Motion Representations.}
Jointly modeling whole-body motion across the observed and future intervals achieves 92.8\% success, compared with 89.7\% for forecasting alone. This supports transferable predictive coordination representations learned from ongoing motion and its continuation as one temporal sequence. We compare motion features extracted after 1, 2, 4, 8, and 10 Euler updates along a ten-step denoising trajectory. One-step extraction performs best at 92.8\%, versus 86.1\% at step 10 (Fig.~\ref{fig:ablation_analysis}(b)). Consistent with using partial-denoising features for control~\cite{ma2026dit4dit}, further motion denoising does not improve downstream success in this setting.

\noindent\textbf{c) Dual-Prior Transfer and Fusion.}
To assess dedicated coordination modeling, we compare extending the interaction VLM with autoregressive body prediction against learning a separate motion branch. Body-Token VLA starts from the same interaction initialization, with matched motion-data sources, target definitions, visual history, and adaptation budgets. Its enlarged Action Expert targets 880M parameters, the combined budget of Full's Motion and Action Experts. On six SIMPLE tasks, Full achieves 92.8\% versus 86.1\% for Body-Token VLA, gaining 6.7 points (Table~\ref{tab:ablation_studies}).

The 6.7-point gain compares the two transfer strategies as trained. Full also uses partially labeled motion windows and camera-trajectory conditioning during pretraining. Hand-action supervision grounds visual--language context in object-directed interaction. Whole-body supervision captures spatial coupling across body parts and continuous temporal evolution. Different approaches and postures can realize the same interaction goal. Motion DiT jointly learns historical reconstruction and future prediction through continuous denoising and bidirectional temporal interaction, directly conditioning actions on its motion features. Body-Token VLA transfers input-prefix features shaped by body-token prediction. Independent human-motion pretraining preserves the interaction initialization and establishes a dedicated coordination representation. Robot training then jointly adapts the two priors for unified action generation. Serial fusion further improves success from 89.4\% with joint cross-attention to 92.8\%. Separate cross-attention modules avoid shared attention normalization across the longer interaction and shorter motion sequences, enabling dedicated retrieval from each prior. Repeated gated updates progressively integrate their complementary information into the evolving action representation across successive Transformer layers.

%% file: sec/4_ablation_table.tex
\begin{table}[t]
    \centering
    \caption{\textbf{Transfer and fusion.} SIMPLE success (\%) on six tasks, with 360 trials per variant. The Body-Token Action Expert targets the combined 880M budget of Full's Motion and Action Experts.}
    \label{tab:ablation_studies}
    \label{tab:shared_prior_pretraining}
    \small
    \setlength{\tabcolsep}{2.5pt}
    \renewcommand{\arraystretch}{1.10}
    \begin{tabular*}{\columnwidth}{@{\extracolsep{\fill}}l*{4}{c}@{}}
        \toprule
        Variant & L0 & L1 & L2 & Overall \\
        \midrule
        Body-Token VLA & 94.2 & 86.7 & 77.5 & 86.1 \\
        Joint cross-attention & 95.0 & 89.2 & 84.2 & 89.4 \\
        \textbf{Full (serial)} & \textbf{97.5} & \textbf{93.3} & \textbf{87.5} & \textbf{92.8} \\
        \bottomrule
    \end{tabular*}
\end{table}

%% file: sec/4_ablation_analysis_figure.tex
\begin{figure}[t]
    \centering
    \includegraphics[width=\columnwidth]{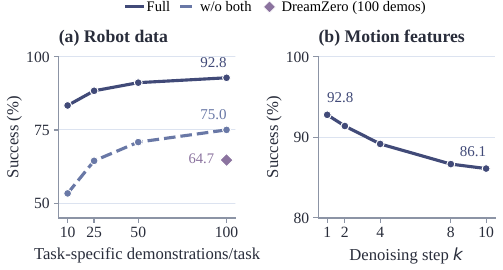}
    \caption{\textbf{Human-prior analysis.} Overall SIMPLE success (\%). (a) Task-specific demonstrations/task; diamond: DreamZero at 100. (b) Euler denoising steps before motion feature extraction.}
    \label{fig:ablation_analysis}
    \label{fig:motion_denoising_steps}
\end{figure}

%% file: sec/5_conclusion.tex
\section{Conclusion}
\label{sec:conclusion}

We presented $\Sigma_0$, a framework for transferring human priors to humanoid loco-manipulation. Human hand-interaction pretraining provides task-relevant interaction representations, while a dedicated motion DiT learns whole-body coordination through historical reconstruction and future prediction. The experts are pretrained separately and jointly adapted to robot-native actions, reflecting the complementary demands of interaction understanding and whole-body coordination. Across simulation and real-world tasks, experiments support this structured transfer of human knowledge for coordinated whole-body execution with limited task-specific robot demonstrations. Future work will explore augmenting large pretrained manipulation VLAs and world action models with comparatively small amounts of aligned egocentric video and whole-body motion data. This direction could enable humanoid foundation models to inherit existing interaction knowledge while acquiring the coordination required for loco-manipulation.

%% file: sec/5_llm_usage.tex
\section*{LLM Usage Statement}
OpenAI Codex assisted with English translation, manuscript editing, LaTeX preparation, plotting scripts, and consistency checks of terminology, equations, and references. The authors are responsible for all scientific claims, citations, and results.